\documentclass[journal]{IEEEtran}
\usepackage{amsmath,amsfonts}
\usepackage{placeins}
\usepackage{ragged2e}
\usepackage[export]{adjustbox}
\usepackage{algorithmic}
\usepackage{algorithm}
\usepackage{array}
\usepackage[caption=false,font=normalsize,labelfont=sf,textfont=sf]{subfig}
\usepackage[colorlinks=true, linkcolor=blue, citecolor=blue, urlcolor=blue]{hyperref}
\usepackage{booktabs}
\usepackage{textcomp}
\usepackage{multirow}
\usepackage{makecell}
\usepackage{stfloats}
\usepackage{url}
\usepackage{pifont}
\usepackage{amsmath}
\usepackage{threeparttable}
\usepackage[all]{hypcap}
\usepackage{array}
\usepackage[table]{xcolor}
\usepackage{pifont}
\usepackage{verbatim}
\usepackage{graphicx}
\usepackage{cite}
\usepackage{cleveref}
\crefname{figure}{Fig.}{Figs.}
\crefname{table}{TABLE}{TABLES}
\usepackage{orcidlink}
\author{%
    Shunyao~Zhang\textsuperscript{\orcidlink{0000-0002-7928-0441}}, %
    Yingfeng~Cai\textsuperscript{\orcidlink{0000-0002-0633-9887}},~\IEEEmembership{Senior~Member,~IEEE}, %
    Ziheng~Lu\textsuperscript{\orcidlink{0009-0003-1754-9374}}, %
    Zhuoyi~Jiang\textsuperscript{\orcidlink{0009-0000-9700-577X}}, %
    Caizhen~He\textsuperscript{\orcidlink{0000-0002-0815-3226}}, %
    Qilong~Wang\textsuperscript{\orcidlink{0009-0005-2808-4159}}, %
    Long~Chen\textsuperscript{\orcidlink{0000-0002-2079-3867}}, %
    and~Hai~Wang\textsuperscript{\orcidlink{0000-0002-9136-8091}},~\IEEEmembership{Senior~Member,~IEEE}%
    \thanks{This work has been supported by the National Natural Science Foundation of China (52225212, 52472433), the Jiangsu Province Frontier Technology Research and Development Plan (BF2025082). (\textit{Corresponding author: Yingfeng Cai and Hai Wang.})}
    \thanks{Shunyao Zhang, Yingfeng Cai, Ziheng Lu, and Long Chen are with the Automotive Engineering Research Institute, Jiangsu University, Zhenjiang 212013, China (e-mail: ca19p@163.com; caicaixiao0304@126.com; 2112204019@stmail.ujs.edu.cn; chenlong@ujs.edu.cn).}
    \thanks{Zhuoyi Jiang, Caizhen He, Qilong Wang, and Hai Wang are with the School of Automotive and Traffic Engineering, Jiangsu University, Zhenjiang 212013, China (e-mail: jiangzhuoyi960528@gmail.com; 1771501144@qq.com; 1324356193@qq.com; wanghai1019@163.com).}
}

\newcommand{\IEEEpreprintnotice}{This work has been submitted to the IEEE for possible publication. Copyright may be transferred without notice, after which this version may no longer be accessible.}

\makeatletter

\let\IEEEpreprint@originaltitlepagestyle\ps@IEEEtitlepagestyle
\let\IEEEpreprint@originalheadings\ps@headings

\def\ps@IEEEtitlepagestyle{%
    \IEEEpreprint@originaltitlepagestyle
    \def\@oddhead{%
        \hbox{}\@IEEEheaderstyle
        \IEEEpreprintnotice\hfil\thepage
    }%
    \def\@evenhead{%
        \@IEEEheaderstyle
        \thepage\hfil\IEEEpreprintnotice\hbox{}
    }%
}

\def\ps@headings{%
    \IEEEpreprint@originalheadings
    \def\@oddhead{%
        \hbox{}\@IEEEheaderstyle\hfil\thepage
    }%
    \def\@evenhead{%
        \@IEEEheaderstyle\thepage\hfil\hbox{}
    }%
}

\makeatother

\begin{document}
\title{RAMACoBench: A Real-Time Asynchronous Closed-Loop Benchmark for Autonomous Driving under Realistic Temporal Constraints}

\pagestyle{headings}

\maketitle

\begin{abstract}
    As autonomous driving models become increasingly capable and computationally intensive, balancing model complexity with real-time execution has emerged as a crucial challenge. However, many existing closed-loop benchmarks still rely on synchronous lockstep execution, where the simulation environment remains frozen during algorithm computation. As a result, runtime latency and its impact on actuation timing are largely masked, obscuring temporal misalignment among observation, decision-making, and actuation. Meanwhile, route-level aggregate metrics provide limited insight into how driving performance evolves over sustained operation. To address these limitations, we present RAMACoBench, a real-time asynchronous closed-loop benchmark designed to capture the temporal characteristics of real-world autonomous driving systems. Through process separation and asynchronous execution, RAMACoBench decouples the driving pipeline from environment progression, allowing actual runtime latency to directly affect actuation timing and naturally expose decision delays, information staleness, and other temporal pressures encountered in real-world deployment. On this foundation, RAMACoBench further integrates sustained long-horizon operation with online time-resolved evaluation and introduces a hierarchical multidimensional evaluation system for fine-grained performance assessment. Experimental results show that the asynchronous mechanism of RAMACoBench effectively exposes temporal effects obscured by synchronous lockstep execution, while the relative performance of representative driving methods differs from that observed in mainstream synchronous benchmarks. Long-horizon experiments further reveal method-specific performance patterns and bottlenecks during sustained closed-loop operation. Overall, RAMACoBench provides a unified benchmark for system-level closed-loop evaluation under realistic temporal constraints.

\end{abstract}


%
\IEEEpeerreviewmaketitle

\section{Introduction}
\label{sec:introduction}
\IEEEPARstart{R}{}ecent advances in autonomous driving (AD) have substantially enhanced the cognitive capabilities and architectural complexity of driving systems. Research in this field has evolved from conventional modular pipelines~\cite{paden2016survey} and early end-to-end driving models~\cite{bojarski2016end} toward unified neural network architectures that jointly model perception, prediction, and planning~\cite{hu2022st},~\cite{hu2023planning}, and further toward multimodal driving models that integrate vision, language, and action~\cite{shao2024lmdrive},~\cite{sima2024drivelm}. While these advances enable richer scene understanding and more sophisticated driving behaviors, they also introduce increasingly complex temporal modeling, multi-sensor fusion, and deep reasoning processes. This gives rise to a fundamental yet often overlooked contradiction: driving intelligence is becoming increasingly computationally intensive, whereas the physical traffic environment never waits for computation to complete~\cite{li2020towards}.

An autonomous vehicle is inherently a real-time closed-loop system embedded in the continuously evolving traffic environment. Sensors acquire information at different times, disparate functional modules operate at distinct frequencies, and both data processing and inter-module communication consume non-negligible physical time. This means that driving decisions can only be dispatched for actuation after a sequence of processing stages, during which both the ego vehicle and surrounding traffic continue to evolve. Therefore, the practical performance of an AD system depends not only on what decisions it generates, but critically on whether the underlying information remains temporally valid upon execution and whether the resulting decisions remain applicable to the already-shifted traffic states.

Existing AD evaluation paradigms only partially capture these temporal dynamics. Open-loop evaluation based on offline datasets enables efficient and reproducible assessment of perception, prediction, and planning performance~\cite{caesar2020nuscenes}, but cannot reflect the feedback effects of vehicle actions on subsequent states and interactions. Closed-loop simulation therefore serves as a standard tool for benchmarking AD systems~\cite{dosovitskiy2017carla},~\cite{codevilla2018end}. Established benchmarks such as CARLA Leaderboard and Bench2Drive provide standardized environments, routes, scenarios, and metrics. Nevertheless, many simulation-based closed-loop evaluation protocols, particularly leaderboard-style benchmarks in the CARLA ecosystem, still rely on synchronous or lockstep execution~\cite{dosovitskiy2017carla},~\cite{jia2024bench2drive}, in which environment progression is tightly coupled with the computation of the AD system~\cite{zhang2026ramacodrive}. Although this lockstep mechanism facilitates experimental reproducibility and algorithmic comparison, it masks the end-to-end temporal heterogeneity pervasive in real-world AD systems. More fundamentally, the temporal misalignment among observation, decision-making, and actuation is a system-level issue spanning the entire autonomous driving pipeline and cannot be adequately characterized by model inference latency alone.

The impact of such temporal misalignment is also closely linked to the closed-loop operational horizon. A single stale observation or delayed decision does not necessarily trigger an immediate driving failure, as minor temporal discrepancies can often be absorbed by vehicle dynamics or rectified by subsequent low-level control. However, during sustained closed-loop operation, recurring temporal misalignments may progressively alter subsequent system states: deviations in vehicle motion affect future sensory observations, new decisions are made based on these already-evolved states, and repeated corrective actions may further alter the vehicle trajectory. Whether the resulting discrepancies quickly dissipate, remain bounded, or gradually accumulate into long-term performance degradation cannot be adequately revealed through isolated short-horizon scenarios.

This limitation further highlights the importance of long-horizon evaluation. Existing long-route benchmarks, such as Longest6, have already extended closed-loop evaluation to longer operational horizons~\cite{chitta2022transfuser},~\cite{jaeger2023hidden}. However, merely increasing route length does not necessarily make long-term performance evolution observable. Conventional evaluation metrics typically focus on terminal aggregate outcomes, such as route completion or driving scores~\cite{jia2024bench2drive},~\cite{caesar2021nuplan}, obscuring the dynamic evolution of system performance during operation. Consequently, they provide limited insight into when performance degradation begins, at what rate it deteriorates, and whether the system retains the capacity to recover from transient perturbations. Characterizing how autonomous driving performance evolves over time under realistic temporal constraints remains a critical challenge~\cite{lee2008cyber}. This motivates a shift from conventional terminal aggregate evaluation toward online time-resolved evaluation, which can continuously track performance fluctuations throughout closed-loop operation. Building on this temporal characterization, multidimensional behavioral decomposition further reveals how such changes manifest across different driving dimensions~\cite{caesar2021nuplan},~\cite{montali2023waymo},~\cite{de2023standards}.

In summary, realistic closed-loop evaluation calls for the coordinated consideration of three intertwined dimensions: Temporal Realism, which preserves the asynchronous timing relationships and temporal heterogeneity inherent in physical systems; Horizon Realism, which exposes how these temporal effects accumulate and evolve over sustained operation; and Online Time-resolved Evaluation, which renders this dynamic evolution continuously observable and diagnosable.

\begin{figure}[t]
  \centering
   \includegraphics[width=\linewidth]{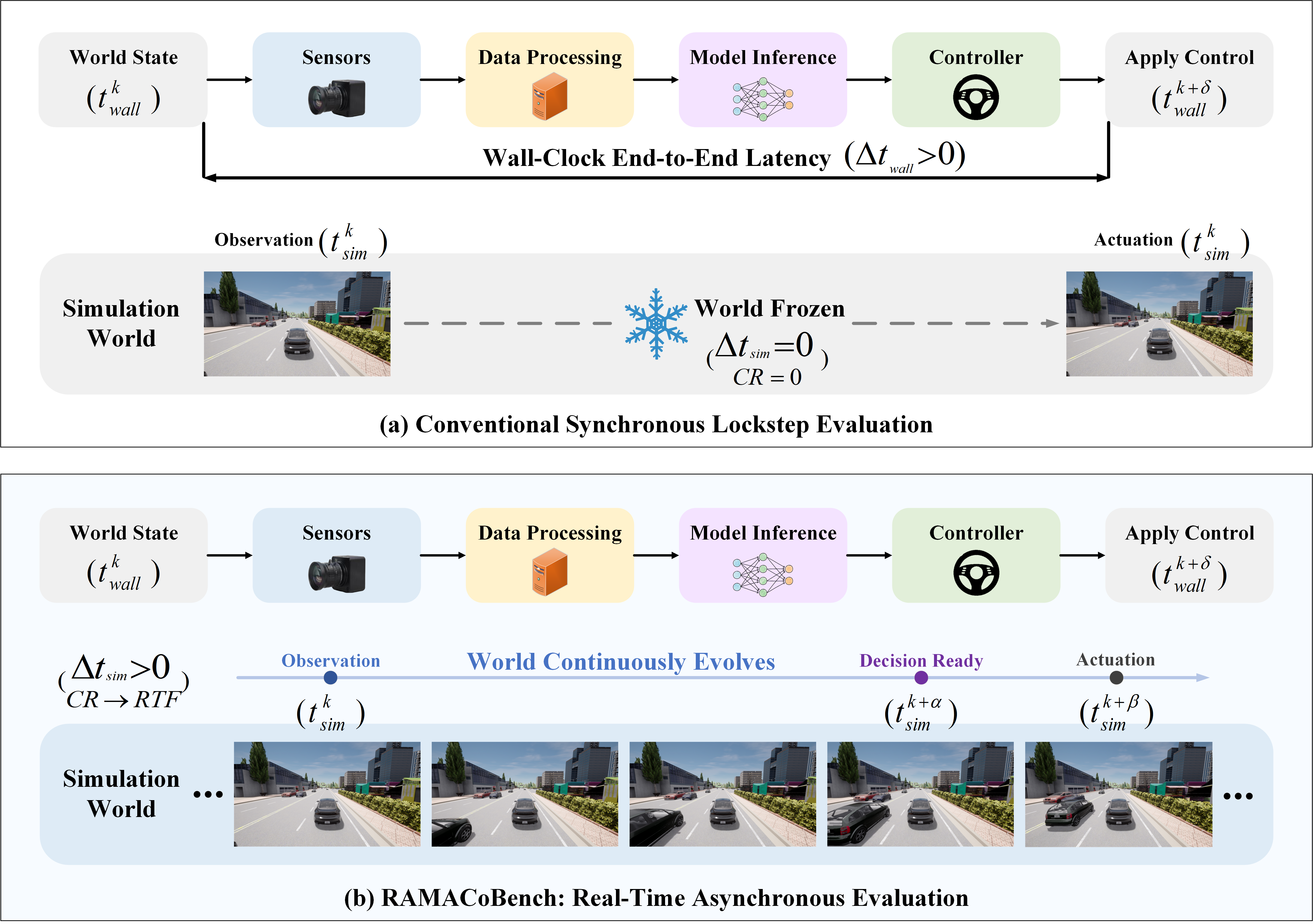}
   \caption{Comparison of temporal semantics between conventional synchronous lockstep evaluation and RAMACoBench. Synchronous evaluation freezes the simulation world during algorithm computation, whereas RAMACoBench enables continuous world evolution, allowing runtime latency to manifest naturally in closed-loop dynamics.}
   \label{fig:one}
\end{figure}

To address these challenges, we propose RAMACoBench, a real-time asynchronous closed-loop benchmark designed to capture the temporal characteristics of real-world autonomous driving systems. Unlike conventional synchronous evaluation, in which the simulation world remains frozen during algorithm computation, RAMACoBench enables the environment to evolve continuously while heterogeneous modules execute asynchronously and independently, as illustrated in \cref{fig:one}. Consequently, it explicitly exposes system-level temporal phenomena during closed-loop operation, including cross-sensor temporal misalignment, heterogeneous processing and communication latencies, disparate update frequencies, data staleness, frame drops, and delayed decision availability. Building on this foundation, RAMACoBench combines sustained long-horizon driving with online time-resolved evaluation to generate dynamic performance trajectories that reveal how closed-loop performance evolves and recovers over time. A hierarchical multidimensional evaluation protocol further distinguishes task efficiency from driving quality and provides behavioral interpretation from the perspectives of efficiency, safety, comfort, and traffic harmony.

Through this design, RAMACoBench extends closed-loop evaluation beyond outcome-based comparisons under idealized synchronous conditions toward a more comprehensive system-level assessment that characterizes both driving performance and its long-term evolution under realistic temporal constraints. The main contributions of this work are summarized as follows:

\begin{itemize}
  \item We propose RAMACoBench, a real-time asynchronous closed-loop benchmark that establishes asynchronous execution across both environment progression and heterogeneous agent modules, enabling system-level closed-loop evaluation under realistic temporal constraints and revealing temporal effects obscured by conventional synchronous lockstep protocols.
  \item We establish an online time-resolved evaluation mechanism that transforms conventional post-route aggregate scores into continuous performance tracking, enabling temporal profiling of closed-loop performance degradation, stability, and recovery during sustained long-horizon driving.
  \item We design a hierarchical multidimensional evaluation system that distinguishes task efficiency from driving quality, refines conventional safety and comfort metrics, and introduces traffic harmony as a new evaluation dimension, providing an interpretable and fine-grained characterization of closed-loop driving behavior.
\end{itemize}

The remainder of this paper is organized as follows: \Cref{sec:related_works} reviews the related literature. \Cref{sec:method} details the proposed framework and benchmark. \Cref{sec:experiments} reports the experimental results and analysis. Finally, \Cref{sec:conclusion} concludes the paper.

\section{Related Works}
\label{sec:related_works}
\subsection{Autonomous Driving Evaluation Benchmarks}
Autonomous driving evaluation initially relied on offline datasets such as KITTI~\cite{geiger2012we}, nuScenes~\cite{caesar2020nuscenes}, Waymo Open Dataset~\cite{sun2020scalability}, and Argoverse 2~\cite{wilson2023argoverse}, which provide standardized data splits and metrics for perception, tracking, and motion prediction. Since model outputs do not affect subsequent observations or environmental states, these benchmarks remain fundamentally open-loop and provide limited evidence of actual closed-loop driving capability.

To narrow this gap, simulation-based evaluation has become increasingly important. nuPlan~\cite{caesar2021nuplan} combines large-scale real-world driving data with closed-loop planning simulation, while NAVSIM~\cite{dauner2024navsim} evaluates short-horizon trajectory rollouts through data-driven non-reactive simulation. High-fidelity simulators such as CARLA~\cite{dosovitskiy2017carla} further support interactive closed-loop evaluation, leading to representative benchmarks and platforms such as the CARLA Leaderboard and SafeBench~\cite{xu2022safebench}. In end-to-end driving, Town05 Long and Longest6~\cite{jaeger2023hidden} extend the evaluation horizon, whereas Bench2Drive~\cite{jia2024bench2drive} emphasizes diverse scenario categories and driving competencies. Other platforms such as SMARTS~\cite{zhou2021smarts} and MetaDrive~\cite{li2022metadrive} support diverse multi-agent interactions and configurable driving tasks, while Waymax~\cite{gulino2023waymax} and ScenarioNet~\cite{li2023scenarionet} further leverage large-scale real-world driving data to construct data-driven interactive simulation environments. Recently, substantial efforts have further expanded the realism and scope of closed-loop evaluation. DriveE2E~\cite{yu2025drivee2e} maps real-world intersections and dynamic scenarios into CARLA, and subsequent benchmarks further explore reactive traffic modeling~\cite{peng2026nuplan} and generalization under unseen conditions~\cite{gerstenecker2026fail2drive}.

Overall, prior studies have advanced closed-loop evaluation in terms of environmental fidelity, scenario diversity, interaction, and task coverage. However, their evaluation protocols generally focus on driving outcomes and interactions, while largely abstracting away the computational processes, communication patterns, data update mechanisms, and temporal relationships underlying real-world system execution.

\subsection{Temporal Characteristics and Deployment Factors in Closed-Loop Evaluation}
Beyond scenario and traffic environment realism, the temporal semantics of autonomous driving systems also influence closed-loop evaluation. CARLA supports both synchronous and asynchronous modes~\cite{dosovitskiy2017carla}. In synchronous mode, the simulation advances in lockstep with client ticks. While this ensures reproducibility and sensor synchronization, it largely masks runtime latency and its impact on actuation timing, thereby obscuring the effects of real-world execution delays on closed-loop dynamics. Conversely, asynchronous mode decouples simulator progression from client computation, thereby establishing a more realistic temporal relationship among processing latency, data arrival timing, and environment progression.

The impact of runtime latency has been systematically investigated at the perception level. Prior works in streaming perception demonstrate that heavy inference can make observations stale and that computational constraints may alter model rankings~\cite{wang2023we},~\cite{yang2022real}. Subsequent studies further examine dynamic runtime delays and device-dependent latency~\cite{zhang2025transtreaming},~\cite{peng2025towards}. At the system level, Pylot~\cite{gog2021pylot} studies how the latency and accuracy of models and algorithms affect end-to-end driving behavior, while D3~\cite{gog2022d3} and later scheduling studies~\cite{sun2023real} address dynamic deadlines, heterogeneous-rate tasks, and end-to-end latency. However, these efforts primarily focus on analyzing or optimizing runtime timing, rather than embedding such temporal dynamics into the execution semantics of closed-loop evaluation.

At the benchmark level, recent efforts such as Bench2Drive-Robust~\cite{zhang2026bench2drive} introduce deployment perturbations, incorporating discrete delays of 100 ms, 200 ms, and 500 ms within the computation-control pipeline. However, its implementation remains synchronous, converting latency into discrete control cycles rather than allowing the environment to evolve continuously during actual wall-clock computation. In contrast, real-world temporal dynamics are not governed solely by predefined delays, but emerge from complex system-level heterogeneity, including asynchronous sensor sampling, heterogeneous module frequencies, variable communication delays, and runtime data staleness or overwriting. Existing perturbation studies evaluate model robustness under isolated disturbances, yet how runtime temporal heterogeneity manifests in closed-loop dynamics and how the resulting system-level effects can be evaluated remain insufficiently explored.

\subsection{Long-Horizon and Multidimensional Closed-Loop Driving Evaluation}
The evaluation horizon is another key factor affecting the observability of closed-loop performance. Existing benchmarks mainly follow two complementary paradigms: structured short scenarios for efficient coverage of specific events and capability-level analysis, and sustained long-route protocols for exposing systems to prolonged interactions, evolving states, and potential error accumulation.

Alongside the expansion of evaluation horizons, metrics have moved beyond route completion toward multidimensional assessments of driving performance. CARLA Leaderboard records route completion, infractions, collisions, deviations, and blockages~\cite{dosovitskiy2017carla}, while nuPlan evaluates multiple dimensions including safety, driving progress, speed-limit compliance, and comfort~\cite{caesar2021nuplan}. Prior studies have further examined passenger comfort through acceleration and jerk~\cite{de2023standards}, socially compatible interactions with surrounding road users~\cite{schwarting2019social}, and the broader effects of automated vehicles on traffic-flow performance~\cite{stern2018dissipation},~\cite{zhang2026mixed}. Nevertheless, mainstream closed-loop evaluation still focuses predominantly on ego-vehicle task execution, safety, compliance, and kinematic quality, while impacts on surrounding traffic are less systematically incorporated.

Furthermore, long-route execution and multidimensional metrics do not directly reveal long-term performance evolution. Benchmark results are typically aggregated into route-level or scenario-level scalar scores, which obscure when performance degradation begins, how long it persists, whether it compounds over time, and whether performance recovers after transient disturbances. Consequently, there remains a lack of dedicated evaluation mechanisms capable of jointly characterizing system-level temporal heterogeneity, sustained long-horizon operation, and performance evolution over time.

\section{Methodology}
\label{sec:method}
\begin{figure*}[t]
  \centering
   \includegraphics[width=\linewidth]{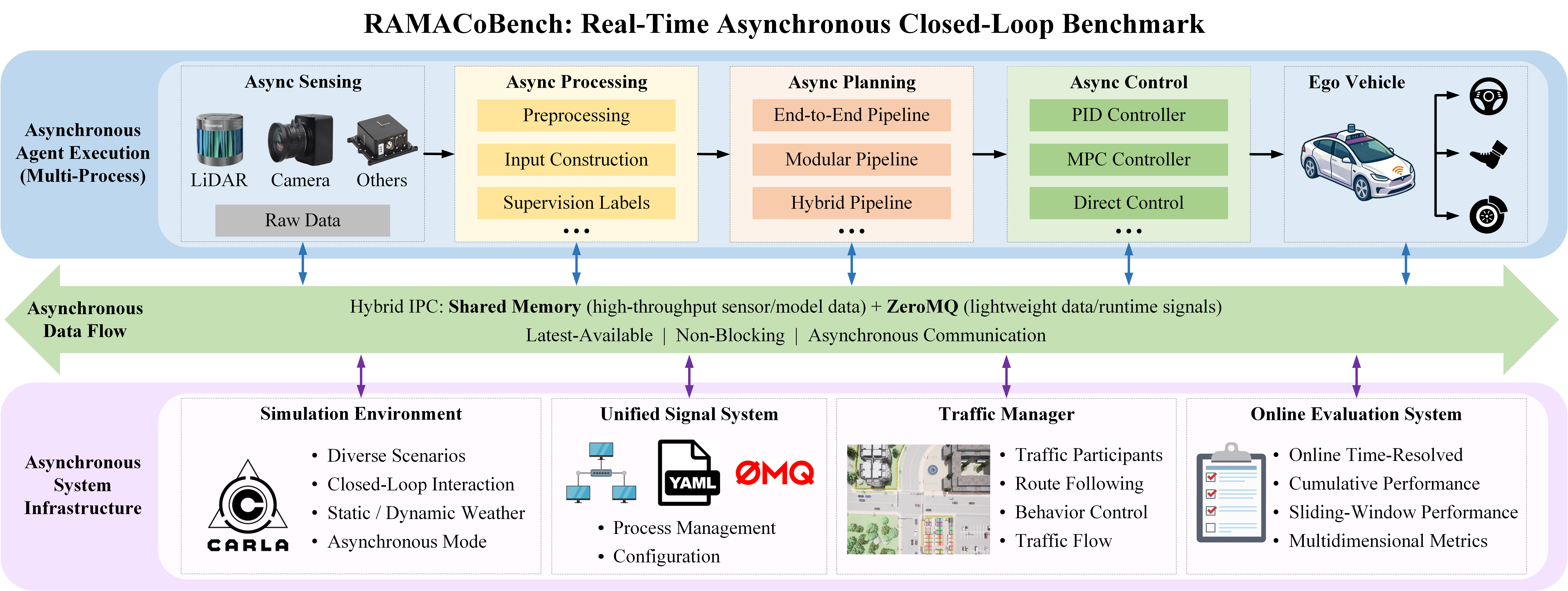}
   \caption{Overview of the RAMACoBench architecture. The framework decouples the driving pipeline into independently operating modules coordinated via hybrid IPC. Together with continuous environment progression and online evaluation, this design naturally captures realistic runtime dynamics and their closed-loop impacts on driving performance.}
   \label{fig:two}
\end{figure*}

RAMACoBench aims to provide a closed-loop benchmark for autonomous driving systems that more faithfully reflects realistic temporal constraints. To this end, we restructure the conventional synchronous lockstep evaluation pipeline into multiple asynchronous modules that operate independently and coordinate via inter-process communication (IPC). This design allows sensor timing discrepancies, system-level latencies, and model computational overhead incurred during runtime to alter information freshness and decision availability, thereby influencing subsequent closed-loop state evolution. The overall architecture is illustrated in \cref{fig:two}.

\subsection{Problem Formulation and Evaluation Scope}

\begin{table*}[t]
\centering
\caption{Comparison with representative closed-loop autonomous driving benchmarks}
\label{table:benchmark_comparison}
\fontsize{6.5}{8.2}\selectfont
\setlength{\tabcolsep}{3pt}
\renewcommand{\arraystretch}{1.15}
\setlength{\aboverulesep}{0.05ex}
\setlength{\belowrulesep}{0.05ex}

\begin{threeparttable}
\begin{tabular}{
>{\raggedright\arraybackslash}m{2.40cm}
>{\raggedright\arraybackslash}m{2.55cm}
>{\raggedright\arraybackslash}m{2.75cm}
>{\raggedright\arraybackslash}m{2.65cm}
>{\raggedright\arraybackslash}m{1.50cm}
>{\raggedright\arraybackslash}m{2.85cm}
>{\raggedright\arraybackslash}m{1.70cm}
}
\toprule[1pt]

\textbf{Benchmark} &
\textbf{Execution\newline Semantics} &
\textbf{Temporal Heterogeneity\newline Modeling} &
\textbf{Evaluation\newline Protocol} &
\textbf{Time-Resolved\newline Evaluation} &
\textbf{Performance\newline Output} &
\textbf{Multidimensional\newline Metrics} \\

\midrule

CARLA Leaderboard~\cite{dosovitskiy2017carla} &
Synchronous lockstep &
Not explicitly modeled &
Route-based closed-loop evaluation &
\makebox[\linewidth][c]{\ding{55}} &
Route-level aggregate score\newline + infraction statistics &
\makebox[\linewidth][c]{$\triangle$} \\

Longest6~\cite{jaeger2023hidden} &
Synchronous lockstep &
Not explicitly modeled &
Medium-to-long route-based evaluation &
\makebox[\linewidth][c]{\ding{55}} &
Route-level aggregate score\newline + infraction statistics &
\makebox[\linewidth][c]{$\triangle$} \\

Bench2Drive~\cite{jia2024bench2drive} &
Synchronous lockstep &
Not explicitly modeled &
Scenario-centric short-route evaluation &
\makebox[\linewidth][c]{\ding{55}} &
Aggregate + capability-wise\newline scores &
\makebox[\linewidth][c]{\ding{51}} \\

Bench2Drive-Robust~\cite{zhang2026bench2drive} &
Synchronous lockstep\newline + perturbation injection &
Fixed-latency injection &
Scenario-centric short-route evaluation &
\makebox[\linewidth][c]{\ding{55}} &
Aggregate score + robustness\newline degradation &
\makebox[\linewidth][c]{\ding{51}} \\

nuPlan~\cite{caesar2021nuplan} &
Synchronous step-based simulation &
Not explicitly modeled &
Scenario-based closed-loop evaluation &
\makebox[\linewidth][c]{\ding{55}} &
Scenario-level aggregate metrics &
\makebox[\linewidth][c]{\ding{51}} \\

\textbf{RAMACoBench (Ours)} &
\textbf{Real-time asynchronous\newline execution} &
\textbf{Native system-level\newline temporal heterogeneity} &
\textbf{Route-based closed-loop evaluation + sustained long-horizon operation} &
\makebox[\linewidth][c]{\ding{51}} &
\textbf{Time-resolved performance\newline trajectory + aggregate score} &
\makebox[\linewidth][c]{\ding{51}} \\

\bottomrule[1pt]
\end{tabular}

\begin{tablenotes}[flushleft]
\fontsize{6.5}{8}\selectfont
\item \textit{Note:} In Time-Resolved Evaluation, \ding{51} and \ding{55} indicate whether time-resolved evaluation is supported. In Multidimensional Metrics, \ding{51} denotes explicit decomposition across multiple independent dimensions of driving performance or capability, while $\triangle$ denotes the reporting of multiple evaluation indicators without a structured dimension-wise decomposition of driving performance.
\end{tablenotes}

\end{threeparttable}
\end{table*}

The closed-loop performance of an autonomous driving system depends not only on the driving decisions it generates, but also critically on the temporal relationships among observation acquisition, algorithmic computation, and control actuation. To characterize this distinction, we first distinguish between two closed-loop temporal semantics: synchronous lockstep execution and real-time asynchronous execution.

Let $x_{k}$ denote the environment state at the $k$-th simulation step, $o_{k}$ the observation acquired by the autonomous driving system, and $u_{k}$ the control decision generated by the driving model $\pi$ based on the current observation. The conventional synchronous closed-loop process can then be formulated as:

\begin{equation}
\begin{aligned}
u_{k} &= \pi(o_{k})\\
x_{k+1} &= F(x_{k},u_{k})
\end{aligned}
\end{equation}

where $F(\cdot)$ denotes the transition dynamics of the ego vehicle and surrounding traffic environment from the current state to the next simulation state. Under the synchronous lockstep protocol, environment advancement is strictly dependent on client-side computation, with the next simulation step initiated only after the client completes data processing, model inference, and control generation.

However, this tight coupling at the execution-scheduling level does not translate the wall-clock time consumed by computation into a proportional evolution of the traffic environment. Regardless of the actual client-side computation time, the environment remains static at its current state and advances by a predefined simulation timestep only after the control decision is returned. Consequently, synchronous lockstep execution freezes environmental progression during computation, masking the actual impact of computational overhead on closed-loop driving performance.

In contrast, real-world autonomous driving systems exhibit fundamentally distinct temporal characteristics. Heterogeneous sensors typically produce data continuously at their intrinsic sampling rates, while different vehicle modules operate with independent execution cycles and processing overheads. Assume the ego vehicle is equipped with $M$ sensors. Let the observation sequence generated by the $m$-th sensor be denoted as $\{(o_m^i, t_m^i)\}_{i=1}^{\infty}$, where $o_m^i$ represents the $i$-th observation and $t_m^i$ denotes its corresponding sampling timestamp. For a given driving decision, the input actually received by the model can then be expressed as $\{o_1^{i_1}, o_2^{i_2}, \dots, o_M^{i_M}\}$, where $i_m$ denotes the index of the latest available observation from the $m$-th sensor. Since different sensors operate independently at their respective sampling intervals, their observations may correspond to different acquisition times. Consequently, the multimodal inputs utilized for a single driving decision may suffer from cross-sensor temporal misalignment, a common characteristic of real-world autonomous driving systems. RAMACoBench faithfully reproduces this characteristic through independent sensor sampling and asynchronous data arrival, obviating the need for artificial perturbation injection.

Furthermore, let $t_n^{obs}$ denote the observation reference time for the $n$-th driving decision, $t_n^{ready}$ the time at which data processing and model computation are completed and the decision becomes available, and $t_n^{act}$ the time at which the decision enters the vehicle actuation pipeline. Under real-time execution, these timestamps generally satisfy $t_n^{obs} < t_n^{ready} \le t_n^{act}$. Crucially, the states of both the ego vehicle and the surrounding traffic continue to evolve between $t_n^{obs}$ and $t_n^{act}$. Consequently, the environment state encountered at the moment of actual actuation typically differs from the state captured by the observation upon which the decision was formulated. This implies that sensor sampling schedules, data processing overheads, model inference latencies, inter-module communication, and control actuation frequencies are not merely isolated efficiency attributes independent of the driving task. Instead, they directly influence subsequent closed-loop state evolution by altering information freshness, decision availability, and actuation timing. In this paper, we refer to the complex temporal dynamics induced by these asynchronous components as system-level temporal heterogeneity.

Based on the above temporal semantics, RAMACoBench elevates the evaluation target from driving models under idealized synchronous conditions to the complete closed-loop system under realistic temporal constraints. It integrates real-time asynchronous execution, long-horizon closed-loop operation, and online time-resolved evaluation into a unified framework, enabling both aggregate performance assessment and continuous characterization of performance evolution. The key differences between RAMACoBench and representative closed-loop evaluation protocols are summarized in \cref{table:benchmark_comparison}.

\subsection{Asynchronous Parallel Architecture}

To realize the real-time asynchronous execution semantics, RAMACoBench adopts an asynchronous parallel architecture in which environment progression and driving components operate independently. The overall architecture comprises three logical layers: the System Layer, Agent Layer, and Training Layer.

\textit{1) System Layer:} This layer is responsible for the initialization, lifecycle management, and global coordination of the entire simulation environment. It primarily comprises the following components:

\textit{Main Process \& Unified Signal System:} The Main Process serves as the system entry point, launching the simulation world, configuring background traffic and weather conditions, and spawning asynchronous subprocesses. It maintains a Unified Signal System to broadcast global control signals at critical events such as scenario initialization or interruption, ensuring global state consistency across the asynchronous environment.

\textit{Asynchronous Simulation Engine:} Serving as the foundational environment runtime, this engine configures and interfaces with the CARLA server operating in asynchronous mode. Unlike the conventional synchronous lockstep mechanism, it decouples world advancement from algorithm execution, naturally translating the wall-clock latency of model inference and other computational tasks into state discrepancies at actuation time. This engine also integrates an automated environment scheduler that dynamically alters weather and lighting conditions over time, ensuring continuous environmental variation during long-horizon evaluations.

\textit{Online Evaluation System:} Operating as an independent background process, this system continuously tracks agent states and behaviors and computes multidimensional metrics in real time. Beyond route-level statistics, it records the temporal evolution of driving performance to support online time-resolved evaluation. Detailed metrics are presented in \Cref{subsec:eva}.

\textit{2) Agent Layer:} This layer encapsulates the complete execution pipeline required for autonomous vehicles to interact with the environment in real time. Each Vehicle Agent Process is spawned by the Main Process and operates as an independent entity utilizing an asynchronous multi-process architecture:

\textit{Sensors:} Each agent is equipped with a set of multimodal sensors, such as RGB cameras, LiDAR, IMU, and GNSS, according to the input requirements of the evaluated algorithm. Through the callback mechanism, asynchronous I/O and callback dispatch are handled by underlying thread pools, allowing sensors to continuously generate perception data at their respective frequencies while remaining decoupled from other processes and downstream computational loads.

\textit{Data Processing Process:} Acting as an independent consumer, this process continuously ingests raw sensor data for aggregation, normalization, and preprocessing. It converts heterogeneous data streams into processed input representations ready for model consumption and dispatches them to the front-end inference process. For high-throughput data, RAMACoBench primarily employs shared memory for inter-process exchange, reducing the overhead associated with repeated serialization and data copying.

\textit{Front-end Inference Process:} This process continuously fetches the latest available input representations from shared memory to perform forward inference using the evaluated driving model. When upstream data generation outpaces downstream processing, unconsumed intermediate observation frames in shared memory are overwritten by newly arriving data, naturally resulting in frame skipping and varying information freshness. Consequently, differences in actual computational throughput across different algorithms directly translate into differences in observation freshness and decision availability times, obviating the need for artificially injected inference latencies.

These agent modules coordinate asynchronously via a hybrid IPC mechanism, leveraging shared memory for high-throughput sensor streams and model inputs, and ZeroMQ for navigation guidance, runtime states, and other lightweight messages. Furthermore, to accommodate diverse driving methods with heterogeneous sensor configurations, model outputs, and low-level control mechanisms, the Agent Layer also provides a unified adaptation interface while preserving each method's native controller for closed-loop actuation.

\textit{3) Training Layer:} This layer provides the infrastructure to support model training within real-time asynchronous environments. Unlike conventional training paradigms that rely on static offline datasets, this layer generates closed-loop interaction samples in real time during vehicle operation for online training. In this way, the closed-loop dynamics arising from interactions between vehicle control and environmental feedback are implicitly incorporated into model training. This layer primarily comprises the following components:

\textit{Training Process:} This process continuously receives closed-loop interaction samples and their corresponding supervision signals for model training. By varying routes, background traffic, and weather conditions, the training data encompasses diverse driving scenarios.

\textit{Privileged Supervision System:} To reduce reliance on manual annotation during closed-loop training, RAMACoBench leverages privileged simulator information, such as ground-truth ego-vehicle and surrounding traffic states, to generate expert supervision signals.

Together, these layers form the asynchronous architecture of RAMACoBench, providing a unified foundation for long-horizon closed-loop evaluation and time-resolved performance analysis.

\subsection{Online Time-Resolved Evaluation and Multidimensional Metrics}
\label{subsec:eva}
RAMACoBench introduces an online time-resolved evaluation mechanism and evaluates driving performance across four dimensions: efficiency, safety, comfort, and traffic harmony. Throughout closed-loop operation, the evaluation system continuously tracks simulation time, wall-clock time, vehicle states, and traffic events, while maintaining both global cumulative metrics and local sliding-window metrics online, thereby enabling fine-grained analysis of driving performance over long-horizon operation.

\textit{1) Online Time-Resolved Evaluation:} In autonomous driving simulation, due to simulator overhead such as sensor rendering and physics simulation, the progression rate of simulation time often deviates from that of wall-clock time. RAMACoBench therefore tracks both time scales throughout closed-loop operation to characterize their relationship.

Let $\Delta T_{\text{sim}}$ and $\Delta T_{\text{wall}}$ denote the increments of simulation time and wall-clock time over a given sampling interval, respectively. The Real-Time Factor (RTF) is then defined as:

\begin{equation}
\text{RTF} = \frac{\Delta T_{\text{sim}}}{\Delta T_{\text{wall}}}
\end{equation}

The RTF quantifies the relative progression rate of simulation time against wall-clock time, providing a temporal reference for analyzing the real-time operating state of autonomous driving systems.

Building upon this temporal foundation, RAMACoBench maintains both global cumulative evaluation and local sliding-window evaluation. Let $\mathcal{H}(0, t)$ denote the history of vehicle states, route progress, and traffic events up to time $t$. The cumulative performance state can be formalized as:

\begin{equation}
M_{\text{cum}}(t) = \Phi(\mathcal{H}(0, t))
\end{equation}

where $\Phi(\cdot)$ denotes the multidimensional evaluation function defined in this work. During the vehicle operation, the evaluation metrics are updated online, forming cumulative performance trajectories over the entire evaluation period.

However, as the evaluation duration increases, cumulative metrics become increasingly influenced by historical data, potentially obscuring short-term changes in driving performance. To complement these global metrics and capture such transient dynamics, RAMACoBench maintains a sliding time window of length $W = 60\,\text{s}$ and recalculates local performance based on the states and events within the window:

\begin{equation}
M_{W}(t) = \Phi_{W}(\mathcal{H}(t - W, t))
\end{equation}

The sliding window is defined over wall-clock time so that local evaluations across different algorithms correspond to consistent real-world execution durations. Conversely, internal physical quantities involving vehicle kinematics and event frequencies are computed with respect to simulation time, ensuring consistency in their physical interpretation.

By continuously tracking multidimensional metrics alongside local RTF, RAMACoBench enables direct observation of transient fluctuations, sustained degradation, and subsequent recovery throughout long-horizon closed-loop operation.

\begin{table*}[t]
\centering
\caption{Comparison of evaluation metrics}
\label{table:metric_comparison}
\fontsize{6.3}{8.0}\selectfont
\setlength{\tabcolsep}{3pt}
\renewcommand{\arraystretch}{1.15}
\setlength{\aboverulesep}{0.05ex}
\setlength{\belowrulesep}{0.05ex}

\begin{threeparttable}
\begin{tabular}{
>{\raggedright\arraybackslash}m{2.80cm}
>{\raggedright\arraybackslash}m{3.50cm}
>{\raggedright\arraybackslash}m{3.20cm}
>{\raggedright\arraybackslash}m{3.75cm}
>{\raggedright\arraybackslash}m{3.75cm}
}
\toprule[1pt]

\textbf{Evaluation Aspect} &
\textbf{CARLA Leaderboard~\cite{dosovitskiy2017carla}} &
\textbf{Bench2Drive~\cite{jia2024bench2drive}} &
\textbf{nuPlan~\cite{caesar2021nuplan}} &
\textbf{RAMACoBench (Ours)} \\

\midrule

Task Progress \& Efficiency &
Route completion /\newline minimum-speed penalty &
Route completion /\newline driving efficiency &
Ego progress /\newline speed-limit compliance &
\textbf{Route completion /\newline speed-limit compliance} \\
\addlinespace[1.2pt]

Collision Safety &
Collision infractions &
Collision-related metrics &
Collision / TTC related metrics &
\textbf{Distance-normalized collision penalties} \\
\addlinespace[1.2pt]

Traffic-Control Compliance &
Red light / stop sign infractions &
Traffic-sign related evaluation &
No dedicated signal or stop sign metric &
\textbf{Opportunity-based rule compliance} \\
\addlinespace[1.2pt]

Road / Direction Compliance &
Off-road / route deviation &
Outside-lane / route deviation &
Drivable-area / direction compliance &
\textbf{Off-road / wrong-way / route deviation} \\
\addlinespace[1.2pt]

Comfort &
\makebox[\linewidth][c]{\ding{55}} &
Comfort score &
Comfort metrics &
\textbf{Longitudinal jerk / lateral acceleration / steering rate / control hesitation} \\
\addlinespace[1.2pt]

Background-Traffic Progress &
\makebox[\linewidth][c]{\ding{55}} &
\makebox[\linewidth][c]{\ding{55}} &
\makebox[\linewidth][c]{\ding{55}} &
\textbf{Traffic Harmony} \\
\addlinespace[1.2pt]

Metric Aggregation &
Route completion $\times$ infraction penalty &
Driving Score + capability metrics &
Hybrid hierarchical-weighted aggregation &
\textbf{Efficiency $\times$ Driving Quality} \\

\bottomrule[1pt]
\end{tabular}
\end{threeparttable}
\end{table*}

\textit{2) Multidimensional Driving Metrics:} RAMACoBench evaluates closed-loop driving performance across four complementary dimensions: Efficiency, Safety, Comfort, and Traffic Harmony, culminating in a composite performance score that supports both aggregate and time-resolved evaluation. A comparison of the evaluation metrics adopted by RAMACoBench and representative closed-loop benchmarks is provided in \cref{table:metric_comparison}.

\textbf{Efficiency ($E$):} Efficiency measures the driving system’s ability to complete route tasks while discouraging speed infractions. Let $v(t)$ and $v_{\text{lim}}(t)$ denote the ego speed and the localized speed limit at time $t$, respectively. The instantaneous speed compliance score is defined as:

\begin{equation}
s_v(t) = 
\begin{cases}
\left( \dfrac{v_{\text{lim}}(t)}{v(t)} \right)^2, & v(t) > v_{\text{lim}}(t) \\
1.0, & v(t) \le v_{\text{lim}}(t)
\end{cases}
\end{equation}

For an evaluation interval containing $N$ valid speed samples, the speed compliance score $\mathrm{SC}$ is formulated as:

\begin{equation}
\mathrm{SC} = 100 \cdot \frac{1}{N} \sum_{i=1}^{N} s_v(t_i)
\end{equation}

Further denoting the route completion percentage as $\mathrm{RC} \in [0, 100]$, the efficiency score is defined as:

\begin{equation}
E = \frac{\mathrm{RC}}{100} \cdot \mathrm{SC}
\end{equation}

Consequently, a high efficiency score requires substantial route completion without compromising adherence to local speed regulations.

\textbf{Safety ($S$):} Safety is the foremost prerequisite for driving evaluation. Let $c_p$, $c_v$, and $c_s$ denote collision frequencies per unit distance with pedestrians, vehicles, and static obstacles, respectively. Let $r_{\text{sw}}$, $r_{\text{ww}}$, and $r_{\text{dev}}$ represent the duration ratios spent in off-road driving, wrong-way driving, and route deviation, respectively. The basic safety score is defined as:

\begin{equation}
S_{\text{base}} = 100 \cdot 0.5^{c_p} \cdot 0.6^{c_v} \cdot 0.7^{c_s} \cdot (1 - r_{\text{sw}}) \cdot (1 - r_{\text{ww}}) \cdot (1 - 0.5 r_{\text{dev}})
\end{equation}

Beyond tracking conventional collisions and route deviations, RAMACoBench introduces an opportunity-based rule compliance metric to fairly evaluate traffic rule adherence across varying route conditions. Given $N_{\text{opp}}$ valid traffic rule encounters and $N_{\text{vio}}$ corresponding violations, the rule compliance score is:

\begin{equation}
S_{\text{rule}} = 100 \cdot \left( 1 - \frac{N_{\text{vio}}}{N_{\text{opp}}} \right)
\end{equation}

The final safety score combines the basic safety score and the rule compliance score:

\begin{equation}
S = 
\begin{cases}
0.5 \cdot S_{\text{base}} + 0.5 \cdot S_{\text{rule}}, & N_{\text{opp}} > 0 \\
S_{\text{base}}, & \text{otherwise}
\end{cases}
\end{equation}

\textbf{Comfort ($C$):} To quantify ride quality, which is often underrepresented in traditional evaluation systems, RAMACoBench introduces a set of metrics based on vehicle dynamics and control smoothness to penalize abrupt and incoherent driving behaviors. It examines four kinematic and control criteria: the root mean square (RMS) of longitudinal jerk $J_{\text{lon}}$, the RMS of lateral acceleration $A_{\text{lat}}$, the RMS of steering rate $R_{\text{steer}}$, and the throttle-brake alternation frequency $F_{\text{hes}}$.

To account for differences in physical units and numerical ranges, RAMACoBench employs a dual-anchor exponential mapping function to convert these measures into a unified scale of $[0, 100]$. For any raw metric $x$, the mapping function is defined as:

\begin{equation}
\psi(x; T_{\text{g}}, T_{50}) = 100 \cdot \exp \left[ -\ln 2 \cdot \frac{\max(0, x - T_{\text{g}})}{T_{50} - T_{\text{g}}} \right]
\end{equation}

where $T_{\text{g}}$ defines the upper tolerance threshold of the unpenalized range, and $T_{50}$ denotes the half-score calibration anchor. This formulation replaces ad-hoc decay rates with interpretable physical anchors. Applying this normalization yields the longitudinal jerk score $C_{\text{jerk}}$, lateral acceleration score $C_{\text{lat}}$, steering rate score $C_{\text{steer}}$, and control hesitation score $C_{\text{hes}}$. The final comfort score is then defined as:

\begin{equation}
C = 0.35 C_{\text{jerk}} + 0.30 C_{\text{lat}} + 0.20 C_{\text{steer}} + 0.15 C_{\text{hes}}
\end{equation}

\textbf{Traffic Harmony ($H$):} Conventional closed-loop evaluations primarily focus on ego-centric performance, with limited consideration of its effects on surrounding traffic. To address this limitation, RAMACoBench introduces Traffic Harmony to macroscopically quantify the impact of the ego agent's driving behavior on ambient traffic flow efficiency.

For each background traffic participant, the system continuously tracks route progression along its predefined cyclic path, thereby computing the average normalized progress $P_{\text{npc}}(t)$ across all active background participants at time $t$. To prevent late-stage cumulative progression from dominating the overall area under the curve (AUC) during long-horizon evaluation, RAMACoBench introduces a temporal discount factor $\gamma = 0.999$. The discounted AUC of the actual background traffic progress is defined as:

\begin{equation}
A_{\text{actual}} = \int_0^T \gamma^t P_{\text{npc}}(t) \, \mathrm{d}t
\end{equation}

Further defining the reference traffic progression curve as $P_{\text{ref}}(t) = r_{\text{ref}} t$, where $r_{\text{ref}}$ denotes a predefined nominal progression rate for background traffic, the corresponding reference discounted AUC is:

\begin{equation}
A_{\text{ref}} = \int_0^T \gamma^t P_{\text{ref}}(t) \, \mathrm{d}t
\end{equation}

Based on these quantities, the final traffic harmony score is defined as:

\begin{equation}
H = 100 \cdot \operatorname{clip}\left( \frac{A_{\text{actual}}}{A_{\text{ref}}}, 0, 1 \right)
\end{equation}

For local sliding-window evaluation, the system takes the background traffic progression state at the start of the window as the local baseline and computes only the incremental background progression within the window. This yields the local traffic harmony score $H_W$, reflecting background traffic progress during the recent evaluation interval.

\textbf{Composite Score ($P$):} RAMACoBench adopts a hierarchical formulation that distinguishes task efficiency from driving quality. First, the Driving Quality Score $Q$ is formulated as a weighted combination of safety, comfort, and traffic harmony:

\begin{equation}
Q = 0.70 S + 0.15 C + 0.15 H
\end{equation}

where safety is prioritized to reflect its foundational role in autonomous driving. Subsequently, the efficiency metric acts as a gating factor on driving quality, yielding the final composite score:

\begin{equation}
P = \frac{E}{100} \cdot Q
\end{equation}

This hierarchical design establishes an explicit dependency between task efficiency and driving quality. Agents that make insufficient route progress or rely on persistent speeding cannot achieve high composite scores. Conversely, for agents with comparable task efficiency, differences in safety, comfort, and traffic harmony remain clearly distinguishable.

\section{Experiments}
\label{sec:experiments}

\subsection{Experimental Setup}
\label{subsec:exp_set}
\textit{1) Simulation Environment:} Our experiments are conducted in the CARLA simulator~\cite{dosovitskiy2017carla}. To reduce resource contention between simulation and model inference, the simulator is deployed on a dedicated host that is physically decoupled from the main computation host and connected via Ethernet, thereby separating the simulation workload from the model computational workload.

\begin{figure*}[t]
  \centering
   \includegraphics[width=0.80\linewidth]{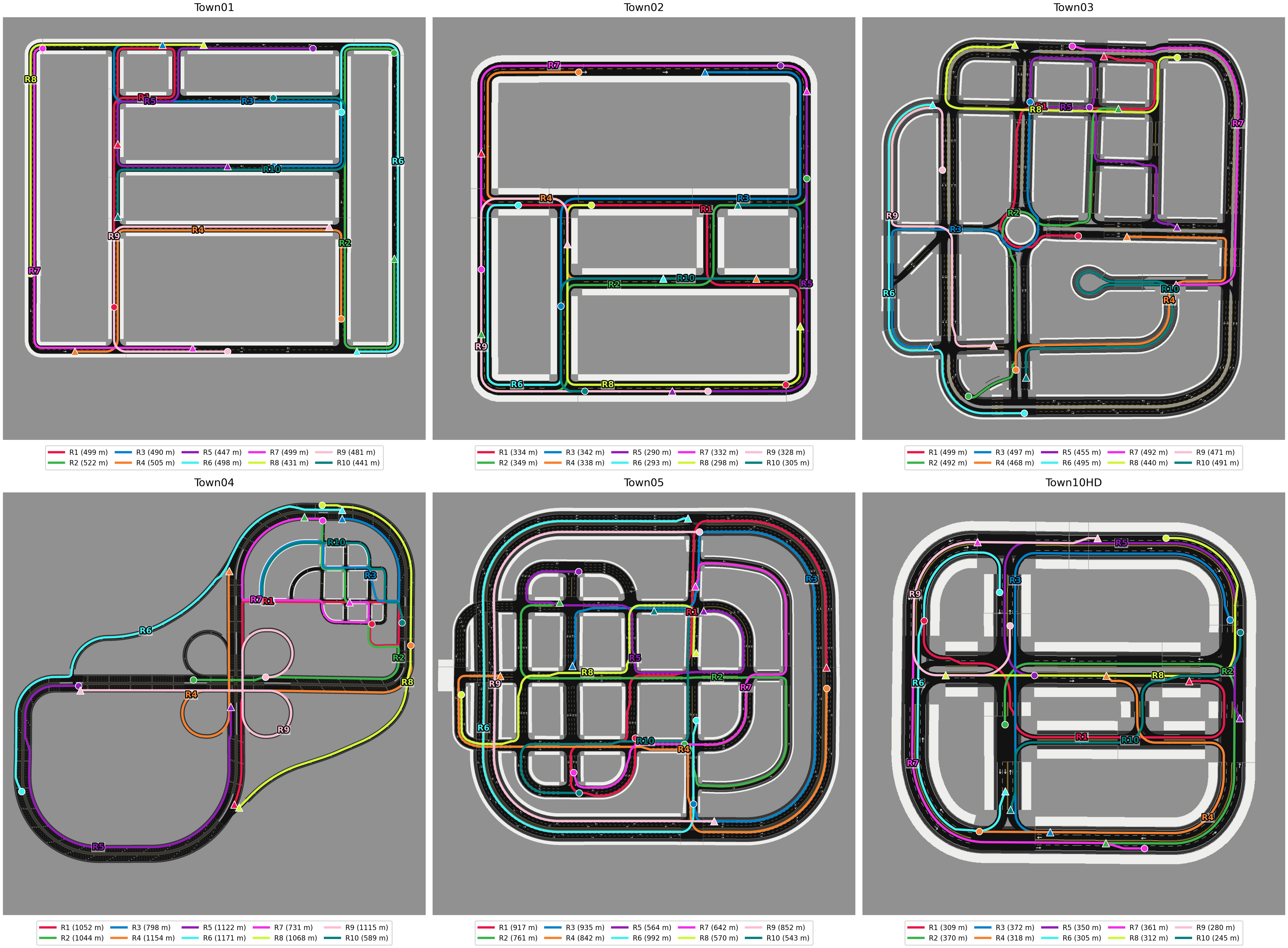}
   \caption{Medium-range evaluation routes across six CARLA towns. Each town contains ten continuous routes under predefined static weather conditions.}
   \label{fig:three}
\end{figure*}

\begin{figure*}[t]
  \centering
   \includegraphics[width=0.80\linewidth]{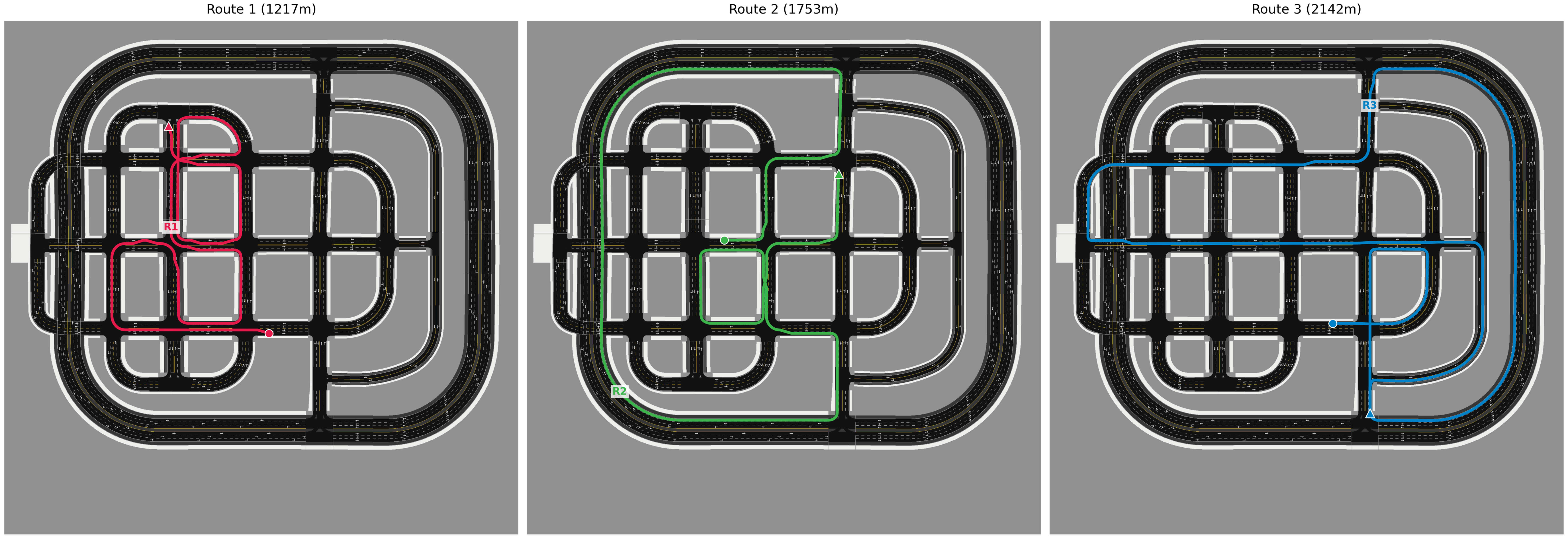}
   \caption{Long-horizon evaluation routes in Town05. The evaluation is conducted on three continuous routes with distinct road and traffic characteristics under dynamic weather conditions.}
   \label{fig:four}
\end{figure*}

To support both standardized quantitative comparisons and sustained long-horizon evaluation, we construct two complementary evaluation protocols. The medium-range evaluation spans six towns, including Town01, Town02, Town03, Town04, Town05, and Town10HD, with ten continuous driving routes in each town, as illustrated in \cref{fig:three}. The long-horizon evaluation is conducted on three continuous routes in Town05 with distinct road and traffic characteristics. These routes respectively cover urban intersections with dense traffic interactions, mixed urban-highway segments, and road sections containing a higher proportion of unsignalized intersections, as shown in \cref{fig:four}.

For the medium-range evaluation, each route is assigned a predefined static weather condition that remains unchanged throughout a single run. The long-horizon evaluation instead adopts a dynamic weather protocol, where ambient weather and illumination conditions are programmatically modulated according to a predefined schedule, allowing the vehicle to experience time-varying environmental conditions.

To reduce random perturbations caused by system-level asynchronous scheduling, we predefine discrete route checkpoints for background traffic participants. This design imposes soft constraints on background traffic while preserving interaction flexibility, thereby maintaining relative consistency in scenario structure and traffic flow across the experiments.

\textit{2) Implementation Details:} We select six representative autonomous driving methods as evaluation baselines, including UniAD~\cite{hu2023planning}, VAD~\cite{jiang2023vad}, TCP-traj~\cite{wu2022trajectory}, TF++~\cite{jaeger2023hidden}, SimLingo~\cite{renz2025simlingo}, and SparseDrive-V2~\cite{sun2026sparsedrivev2}. Each baseline follows the model architecture and basic configuration of its public implementation, with minimal but necessary adaptations to data processing, inference scheduling, and control interfacing for real-time asynchronous execution. The modalities, quantities, mounting poses, and parameter configurations of the model-input sensors used by each method are strictly retained from their original implementations, preserving the native input formulation of each baseline.

Because different methods employ diverse sensor suites, they may impose different rendering workloads on the CARLA server, which can in turn introduce additional variation in simulation progression rate. To reduce this confounding factor in cross-method comparison, we deploy additional dummy load-balancing sensors for methods with lower rendering workloads. These auxiliary sensors are generated solely within the simulator, and their rendered data streams are discarded without being forwarded to the data-processing or inference pipelines. In this way, the simulator-side sensor workloads across all evaluated methods are kept identical or as closely matched as possible.

All methods follow the same route definitions, environmental configurations, and evaluation metrics. The medium-range experiments are quantitatively benchmarked using route-level cumulative metrics, whereas the long-horizon experiments further incorporate online time-resolved evaluation to analyze performance evolution during sustained closed-loop operation.

\begin{table*}[t]
\centering
\caption{Quantitative analysis of system throughput and latency consistency. All evaluations are conducted over a fixed 300~s wall-clock time window, and latency metrics are reported as P50/P90/P99.}
\label{table:system_temporal}
\fontsize{8}{9.5}\selectfont
\setlength{\tabcolsep}{4.2pt}
\renewcommand{\arraystretch}{1.12}

\begin{tabular}{cc|ccc|ccc}
\toprule

\multirow{2}{*}{Execution Paradigm} &
\multirow{2}{*}{Method} &
\multicolumn{3}{c|}{System Throughput} &
\multicolumn{3}{c}{Latency Consistency} \\

\cmidrule{3-8}

& &
World Advancement &
FPS &
RTF &
Sim-time &
Wall-clock &
Consistency Ratio \\

\midrule

\multirow{6}{*}{\makecell{Async-World\\Async-Runtime\\(Ours)}}
& UniAD          & 172.72s & 35.98 & 0.5756 & 384ms/480ms/528ms & 679ms/806ms/870ms & 0.5768 \\
& VAD            & 173.34s & 36.11 & 0.5778 & 288ms/320ms/352ms & 487ms/533ms/570ms & 0.5786 \\
& TCP-traj       & 171.92s & 35.81 & 0.5730 & 32ms/48ms/48ms    & 62ms/67ms/77ms    & 0.5752 \\
& TF++           & 172.91s & 36.02 & 0.5764 & 32ms/32ms/32ms    & 51ms/55ms/63ms    & 0.5765 \\
& SimLingo       & 173.66s & 36.18 & 0.5789 & 224ms/304ms/368ms & 398ms/523ms/641ms & 0.5729 \\
& SparseDrive-V2 & 171.73s & 35.78 & 0.5724 & 64ms/64ms/80ms    & 99ms/104ms/114ms  & 0.5714 \\

\midrule

\multirow{6}{*}{\makecell{Sync-World\\Async-Runtime}}
& UniAD          & 24.19s & 5.03 & 0.0806 & 48ms/48ms/80ms & 667ms/827ms/950ms & 0.0669 \\
& VAD            & 24.14s & 5.03 & 0.0805 & 48ms/48ms/48ms & 539ms/619ms/673ms & 0.0721 \\
& TCP-traj       & 24.19s & 5.03 & 0.0806 & 0ms/0ms/0ms    & 62ms/65ms/72ms    & 0.0000 \\
& TF++           & 24.21s & 5.04 & 0.0806 & 0ms/0ms/0ms    & 52ms/57ms/68ms    & 0.0000 \\
& SimLingo       & 24.24s & 5.04 & 0.0807 & 32ms/48ms/64ms & 479ms/682ms/919ms & 0.0573 \\
& SparseDrive-V2 & 24.19s & 5.03 & 0.0806 & 0ms/32ms/32ms  & 99ms/106ms/118ms  & 0.0722 \\

\midrule

\multirow{6}{*}{\makecell{Sync-World\\Gated-Runtime}}
& UniAD          & 16.61s & 3.46 & 0.0553 & 0ms/0ms/0ms & 517ms/522ms/532ms & 0.0000 \\
& VAD            & 20.06s & 4.18 & 0.0668 & 0ms/0ms/0ms & 384ms/393ms/557ms & 0.0000 \\
& TCP-traj       & 24.18s & 5.03 & 0.0805 & 0ms/0ms/0ms & 63ms/66ms/73ms    & 0.0000 \\
& TF++           & 24.21s & 5.04 & 0.0806 & 0ms/0ms/0ms & 52ms/56ms/61ms    & 0.0000 \\
& SimLingo       & 17.97s & 3.74 & 0.0599 & 0ms/0ms/0ms & 353ms/506ms/558ms & 0.0000 \\
& SparseDrive-V2 & 23.68s & 4.93 & 0.0789 & 0ms/0ms/0ms & 99ms/103ms/113ms  & 0.0000 \\

\bottomrule
\end{tabular}
\end{table*}

\subsection{System-Level Evaluation of Execution Semantics}
\label{subsec:exe_sem}
Conventional synchronous evaluations typically rely on lockstep execution, which tightly couples world advancement with the agent pipeline. As a result, the impact of runtime latency on closed-loop dynamics is largely masked, making the evaluation closer to an idealized time-frozen setting than to real-world deployment. To investigate the temporal correspondence between runtime latency and environment progression across different execution mechanisms, we implement three paradigms within the same system stack:

\begin{itemize}
  \item \textit{Async-World \& Async-Runtime (Ours):} This is the native execution mode of RAMACoBench. The simulation world advances continuously on the server side, while the ego agent and its internal modules are decoupled into independent processes that operate asynchronously without blocking world advancement.
  \item \textit{Sync-World \& Async-Runtime:} In this mode, the simulation world is advanced by an independent client process through a blocking timestep loop, while the agent pipeline remains decoupled from world advancement and internally asynchronous. This setting represents an intermediate paradigm in which concurrency is introduced within the agent, but world advancement is still constrained by synchronous stepping.
  \item \textit{Sync-World \& Gated-Runtime:} This mode most closely resembles the conventional synchronous simulation. World advancement is explicitly triggered when the agent completes its entire runtime pipeline and applies the control command. Throughout the execution interval, the simulation world remains completely frozen, enforcing strict control-gated temporal semantics.
\end{itemize}

To ensure a fair comparison and avoid systematic biases, these paradigms are evaluated under identical environmental configurations. All experiments are conducted over a fixed 300 s wall-clock window, and we monitor the end-to-end runtime latency of the entire pipeline, covering raw sensor ingestion, data processing, model inference, and control actuation. We employ the following system-level metrics to evaluate runtime efficiency and temporal fidelity:

\textit{System Throughput and Efficiency:} We measure simulation FPS, which characterizes the update frequency of the simulation world. An excessively low FPS ($<$10 Hz) typically implies that the integration step of the physics engine is overly large or unstable, which may lead to distorted vehicle dynamics~\cite{dosovitskiy2017carla}. We also report the RTF defined in \Cref{subsec:eva}.

\textit{Latency Consistency Metrics:} These metrics characterize the temporal correspondence between actual end-to-end latency and simulation progression. For each execution cycle, we record two paired latencies: (i) Wall-Clock Latency ($L_{\text{wall}}$): The wall-clock time consumed by the complete pipeline execution on physical hardware, reflecting the authentic computational workload. (ii) Sim-Time Latency ($L_{\text{sim}}$): The amount of simulation time elapsed within the simulation world during this execution process. Crucially, we report the P50, P90, and P99 percentiles of both $L_{\text{wall}}$ and $L_{\text{sim}}$ to examine whether this correspondence is preserved across typical, high-latency, and long-tail execution regimes. To quantify this temporal fidelity, we define the Consistency Ratio as:

\begin{equation}
    \text{CR} = \frac{\sum_{i} \Delta t_{\text{sim},i}}{\sum_{i} \Delta t_{\text{wall},i}}
\end{equation}

where $\Delta t_{\text{wall},i}$ and $\Delta t_{\text{sim},i}$ denote the corresponding wall-clock increment and sim-time increment during the $i$-th execution cycle, respectively. Ideally, CR should converge to the RTF, confirming that end-to-end latency effectively enters the closed-loop process. Conversely, $\text{CR} = 0$ indicates that the system adopts time-frozen semantics, meaning that end-to-end latency is excluded from the closed-loop dynamics and fails to exert any actual impact on the interactive behaviors.

The quantitative results are summarized in \cref{table:system_temporal}. In the Sync-Gated mode, world advancement is explicitly gated by the control loop, so that increasing computational workload directly blocks simulation progress, leading to rapid degradation in both FPS and RTF and ultimately preventing the system from sustaining continuous dynamics. In contrast, the Async-Async mode maintains stable throughput and efficiency across different computational workloads, indicating that the asynchronous architecture effectively decouples computation from world advancement. The Sync-Async mode exhibits only intermediate behavior, suggesting that agent-side concurrency alone is insufficient as long as world advancement remains constrained by synchronous stepping.

More importantly, the latency consistency results further reveal fundamental differences in temporal semantics among these paradigms. In the Sync-Gated mode, both the sim-time latency and the consistency ratio remain at zero, indicating that actual end-to-end latency does not enter the closed-loop dynamics and that the system adopts time-frozen semantics. In the Sync-Async mode, the correspondence between wall-clock latency and simulation-time progression is only partially preserved, with some end-to-end cycles exhibiting limited or even zero simulation-time progression. By contrast, in the Async-Async mode, sim-time latency maintains a stable proportional relationship with wall-clock latency, and the consistency ratio approximately converges to the RTF. This indicates that under asynchronous semantics, end-to-end latency is naturally incorporated into the closed-loop dynamics, thereby establishing temporal semantics that are better aligned with real-world deployment.

\begin{table*}[t]
\centering
\caption{Quantitative comparison of closed-loop driving performance under real-time asynchronous execution. Results are\protect\\ reported as mean $\pm$ standard deviation.}
\label{table:closed_loop_performance}

\fontsize{8.5}{10}\selectfont
\setlength{\tabcolsep}{7pt}
\renewcommand{\arraystretch}{1.15}

\begin{tabular}{l|cc|c|ccc}
\toprule

\multirow{2}{*}{\raisebox{-0.4ex}{Method}} &
\multirow{2}{*}{\raisebox{-0.4ex}{Composite Score $\uparrow$}} &
\multirow{2}{*}{\raisebox{-0.4ex}{Efficiency $\uparrow$}} &
\multicolumn{4}{c}{Driving Quality $\uparrow$} \\

\cmidrule(lr){4-7}

& & &
Score &
Safety &
Comfort &
Traffic Harmony \\

\midrule

UniAD
& 38.42$\pm$27.49
& 58.66$\pm$36.43
& 67.36$\pm$21.19
& 66.50$\pm$28.28
& 85.22$\pm$9.02
& 53.54$\pm$13.10 \\

VAD
& 35.61$\pm$27.98
& 55.20$\pm$34.49
& 62.35$\pm$22.93
& 60.58$\pm$30.01
& 77.21$\pm$11.97
& 55.74$\pm$13.54 \\

TCP-traj
& 44.22$\pm$15.98
& 63.73$\pm$21.48
& \textbf{69.62$\pm$16.47}
& 68.19$\pm$22.68
& \textbf{93.63$\pm$4.24}
& 52.31$\pm$11.85 \\

TF++
& \textbf{60.96$\pm$20.80}
& \textbf{89.77$\pm$20.35}
& 67.35$\pm$16.21
& 67.50$\pm$22.53
& 75.52$\pm$4.21
& \textbf{58.47$\pm$14.52} \\

SimLingo
& 52.95$\pm$26.41
& 75.51$\pm$33.17
& 68.78$\pm$11.91
& \textbf{72.90$\pm$17.28}
& 64.12$\pm$8.59
& 54.19$\pm$10.81 \\

SparseDrive-V2
& 51.84$\pm$26.37
& 80.46$\pm$28.89
& 60.34$\pm$19.20
& 59.24$\pm$27.40
& 68.92$\pm$7.01
& 56.85$\pm$12.14 \\

\bottomrule
\end{tabular}
\end{table*}

\subsection{Closed-Loop Quantitative Evaluation}
\label{subsec:quan_eva}
We further examine the closed-loop performance of different driving methods under real-time asynchronous conditions, as summarized in \cref{table:closed_loop_performance}. Notably, the relative performance of these methods does not fully align with mainstream synchronous benchmark results. Methods that perform strongly in synchronous settings do not necessarily preserve the same advantages under real-time asynchronous execution. Since different benchmarks vary in route composition and metric design, such disparities cannot be attributed to a single factor. Nevertheless, they demonstrate that performance conclusions drawn under conventional synchronous execution are inherently protocol-dependent and may not reliably generalize to real-time asynchronous conditions.

Combined with the system-level temporal analysis in \Cref{subsec:exe_sem}, these results further suggest that closed-loop performance is shaped not only by driving capability, but also by end-to-end latency and its temporal correspondence with environment progression. Under real-time asynchronous execution, end-to-end latency naturally enters the closed-loop dynamics rather than being masked by synchronous lockstep. Consequently, control delays and state mismatches become inherent factors in closed-loop operation, thereby imposing greater demands on model robustness, temporal foresight, and real-time responsiveness.

\begin{figure*}[htpb]
  \centering
   \includegraphics[width=0.95\linewidth]{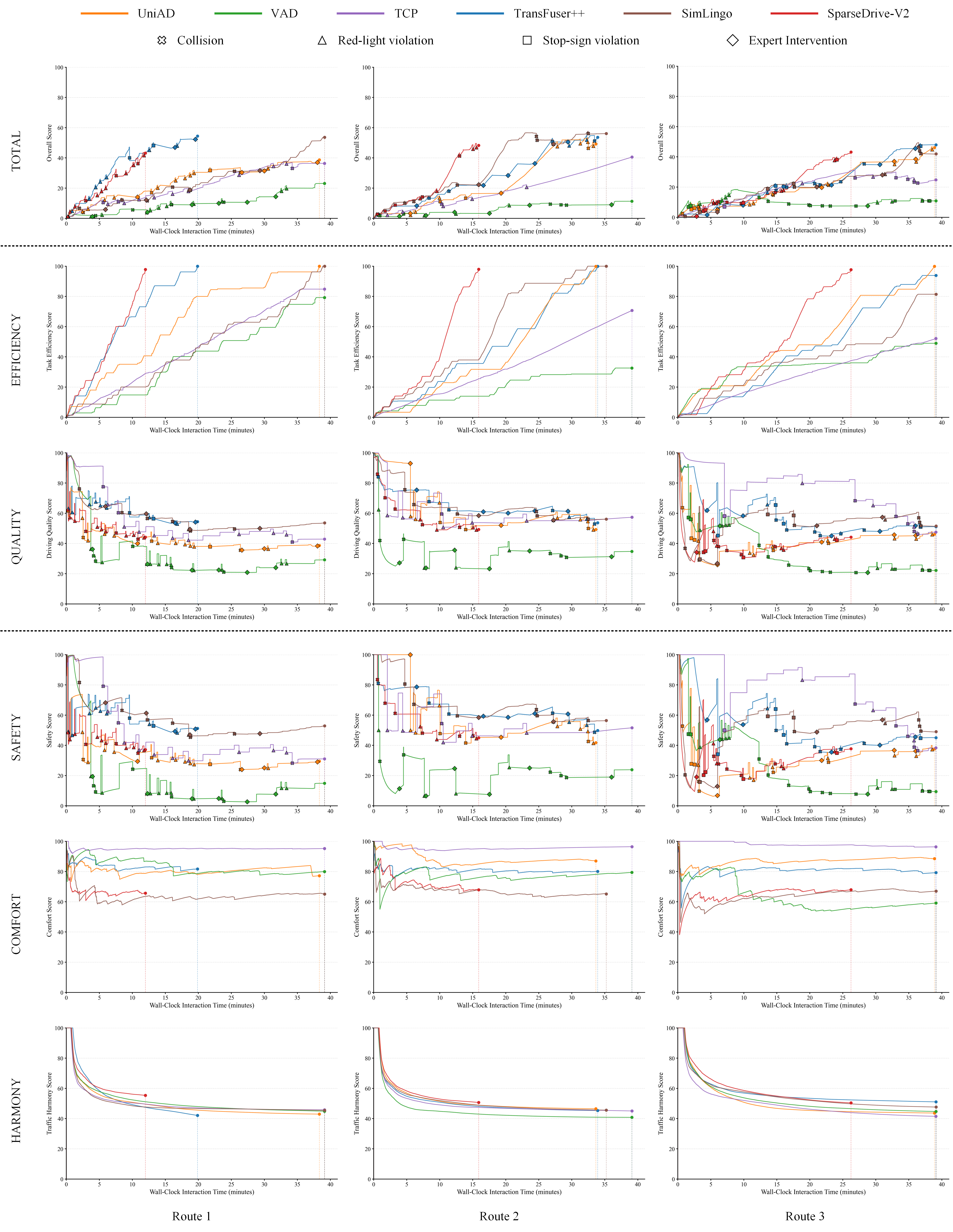}
   \caption{Cumulative performance trajectories of different methods across three long-horizon routes. The curves reveal distinct patterns of performance evolution, with driving events and expert interventions marked along the trajectories.}
   \label{fig:five}
\end{figure*}

The hierarchical evaluation further reveals that similar overall performance can arise from substantially different capability profiles and performance bottlenecks. For instance, SimLingo and SparseDrive-V2 achieve comparable composite scores despite exhibiting different trade-offs between safety and efficiency. This illustrates the value of the multidimensional breakdown in revealing capability trade-offs that are not reflected by the composite score alone.

\subsection{Long-Horizon Online Time-Resolved Evaluation}
To further investigate how driving performance evolves during sustained closed-loop operation, we conduct online time-resolved evaluation on the three long-horizon routes and continuously track performance metrics over wall-clock time. To prevent observations from terminating prematurely due to unrecoverable collisions, off-road states, or prolonged stagnation, the system triggers a position reset and brief expert takeover when the vehicle fails to make effective progress for 60 s of simulation time, after which the evaluated method regains control. Therefore, this section aims to characterize performance evolution over time rather than re-ranking methods according to long-horizon scores.

\begin{figure*}[htpb]
  \centering
   \includegraphics[width=0.95\linewidth]{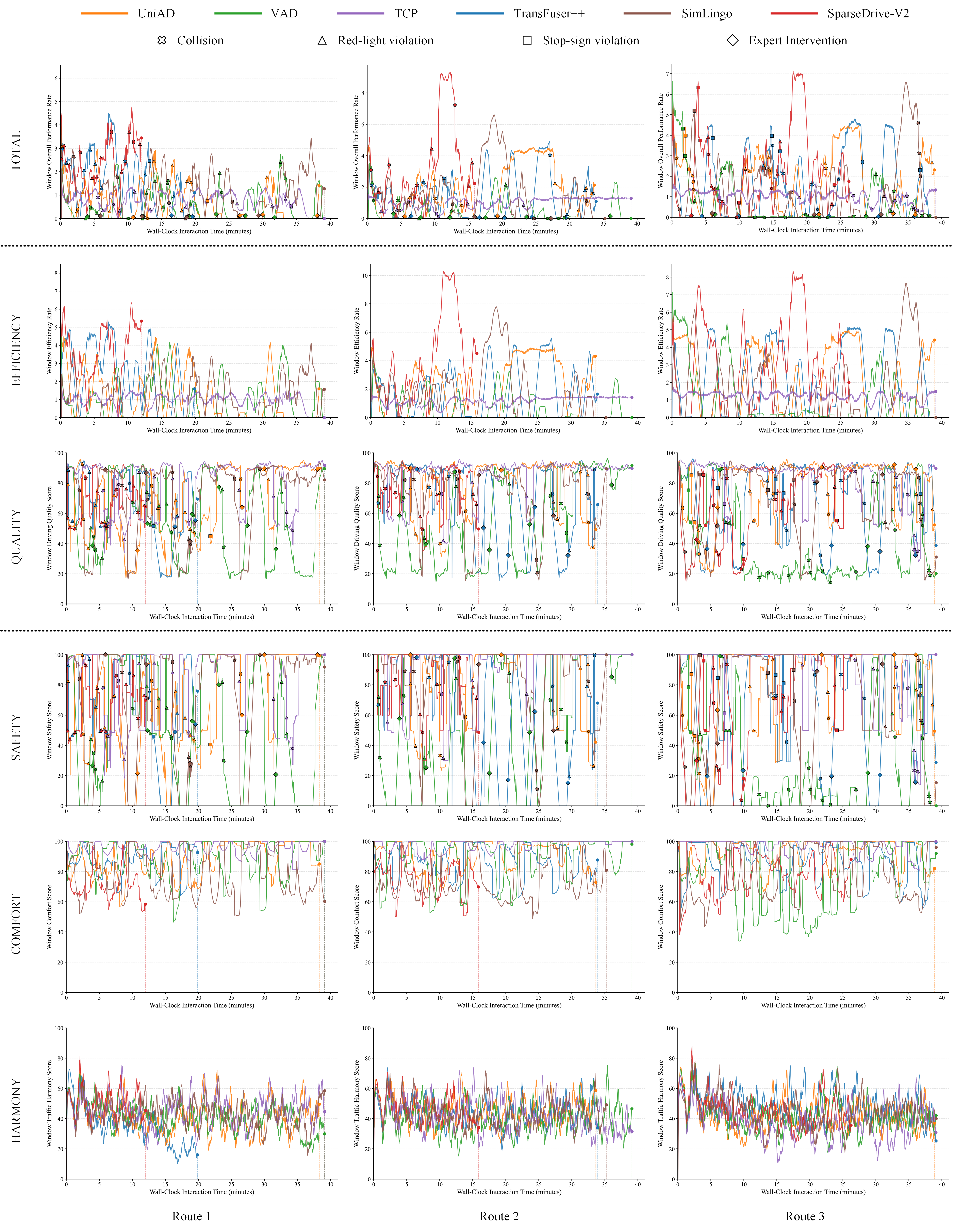}
   \caption{Sliding-window performance trajectories of different methods across three long-horizon routes. The curves reveal localized performance fluctuations and transient behaviors, with driving events and expert interventions marked along the trajectories.}
   \label{fig:six}
\end{figure*}

As shown in \cref{fig:five}, different methods exhibit clearly distinct performance trajectories over long-horizon operation. In particular, all methods encounter varying degrees of collisions, traffic violations, or task stagnation during sustained operation, and most methods trigger multiple expert-assisted recoveries. This demonstrates that current driving methods can still enter unresolvable failure states during long-horizon operation, especially in a real-time asynchronous environment. In addition, some methods exhibit stage-wise degradation in driving quality, whereas others experience prolonged periods of limited task progress. Compared with the medium-range results in \cref{table:closed_loop_performance}, several methods exhibit substantially greater performance degradation under long-horizon operation, while others maintain relatively stable performance, further revealing pronounced differences in long-term robustness and performance bottlenecks.

As historical observations accumulate, cumulative metrics gradually become less sensitive to localized performance fluctuations. RAMACoBench therefore adopts the sliding-window evaluation defined in \Cref{subsec:eva} to provide greater sensitivity to short-term performance dynamics, as illustrated in \cref{fig:six}. Compared with the cumulative trajectories, the sliding-window results expose substantially stronger local variations and method-specific performance regimes that are otherwise progressively obscured by historical accumulation. By combining cumulative and sliding-window evaluation, RAMACoBench characterizes both the overall trend of driving performance and its local temporal evolution, providing a more fine-grained analysis of closed-loop behavior.

\subsection{Discussion}
Our experiments demonstrate that closed-loop driving performance exhibits clear system-level characteristics. It depends not only on the driving capability of the evaluated method, but also on how computational overhead affects information freshness, decision availability, and actuation timing as the environment continues to evolve. Consequently, for end-to-end driving systems that incur non-negligible computational overhead and exhibit heterogeneous execution timing, closed-loop evaluation under idealized synchronous conditions may not fully reflect their actual performance in real-world deployment. To bridge this gap, evaluation should move beyond model-level driving capability and account for system-level runtime behavior and temporal characteristics to provide a more comprehensive assessment.

It should be noted that, due to hardware constraints and simulator rendering workload, the current experiments achieve an RTF of approximately 0.57 under asynchronous execution, rather than a 1:1 correspondence between simulation time and wall-clock time. This implies that the timing pressure imposed on the driving system remains less stringent than that in real-world deployment. However, the primary objective of RAMACoBench is not to require the simulator to always operate at real-time speed, but to remove the lockstep dependency between algorithm execution and environment progression. This allows authentic computational overhead to manifest explicitly and directly affect decision timeliness and closed-loop driving behavior under the current system time scale.

Future work will further optimize simulator rendering, physics computation, and system scheduling to better align the simulation time scale with real-world operation. We will also extend the coverage of evaluated methods and scenarios, and incorporate hardware-in-the-loop experiments to enhance the fidelity and practical utility of our benchmark.

\section{Conclusion}
\label{sec:conclusion}
This paper presents RAMACoBench, a real-time asynchronous closed-loop benchmark designed to capture the temporal characteristics of real-world autonomous driving systems. By integrating real-time asynchronous execution, sustained long-horizon operation, and online time-resolved evaluation into a unified framework, RAMACoBench advances closed-loop evaluation beyond conventional synchronous settings toward system-level assessment under realistic temporal constraints. On this foundation, we further develop a hierarchical multidimensional evaluation system that characterizes closed-loop driving behavior across efficiency, safety, comfort, and traffic harmony.

Experimental results show that RAMACoBench effectively exposes system-level temporal effects obscured by conventional synchronous evaluation, with different methods exhibiting distinct driving performance and long-horizon evolution patterns under real-time asynchronous execution. Furthermore, our findings highlight a critical paradigm shift: autonomous driving evaluation should move beyond assessing model-level driving capability under idealized conditions. Instead, it should examine whether decisions remain timely and effective under realistic temporal pressure, and whether the resulting closed-loop behavior remains robust and stable in a continuously evolving environment.

\ifCLASSOPTIONcaptionsoff
  \newpage
\fi

\bibliographystyle{IEEEtran}
\bibliography{bibtex/bib/IEEEabrv.bib,bibtex/bib/IEEEexample.bib}{}

\begin{IEEEbiography}[{\includegraphics[width=1.02in,keepaspectratio]{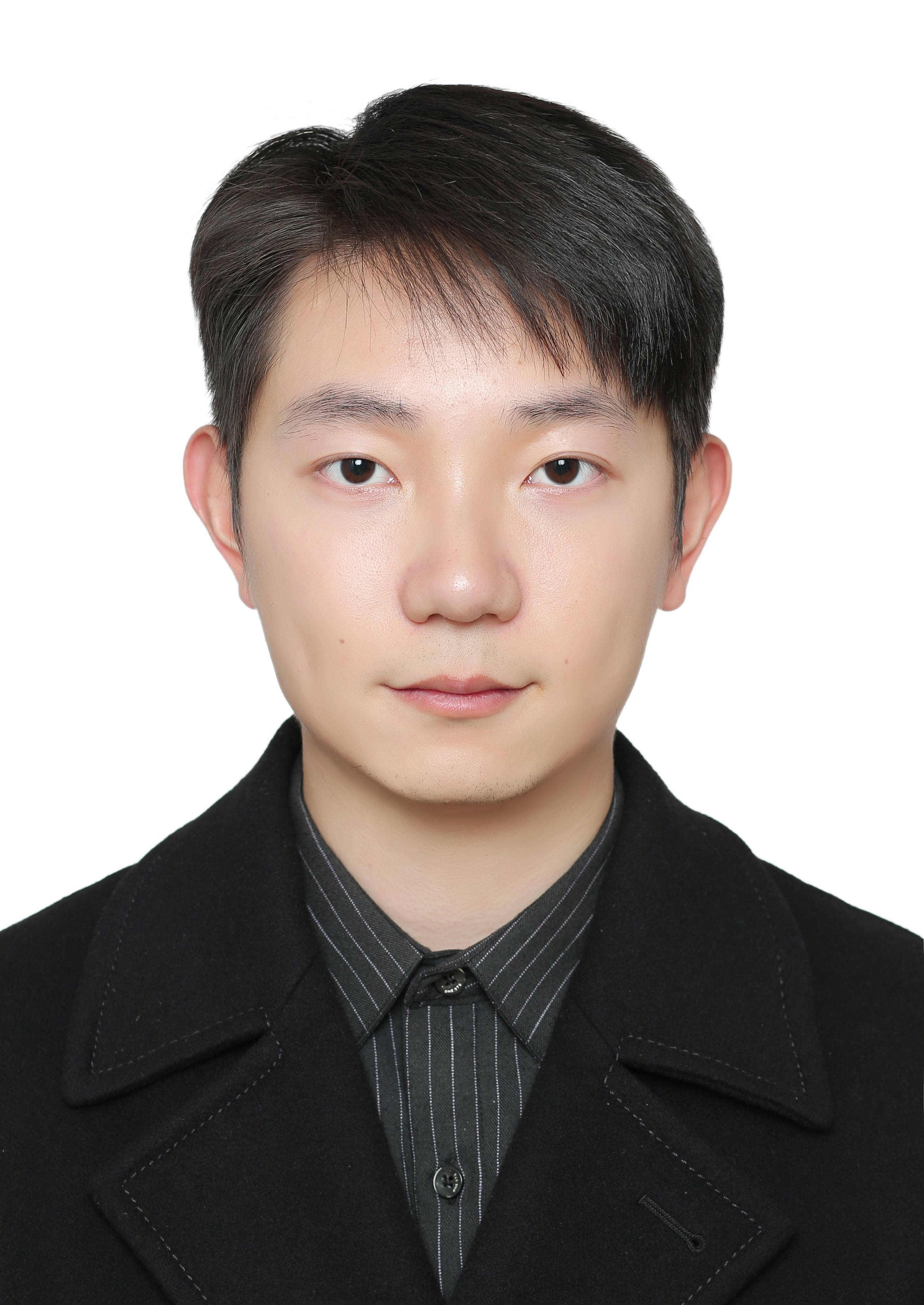}}]{Shunyao Zhang}
    received his B.S. and M.S. degrees from the School of Computer Science and Communication Engineering, Jiangsu University, Zhenjiang, China. He is pursuing his Ph.D. degree at Jiangsu University. His research interests include computer vision, cooperative driving, and intelligent transportation systems.
\end{IEEEbiography}

\begin{IEEEbiography}[{\includegraphics[width=1.02in,keepaspectratio]{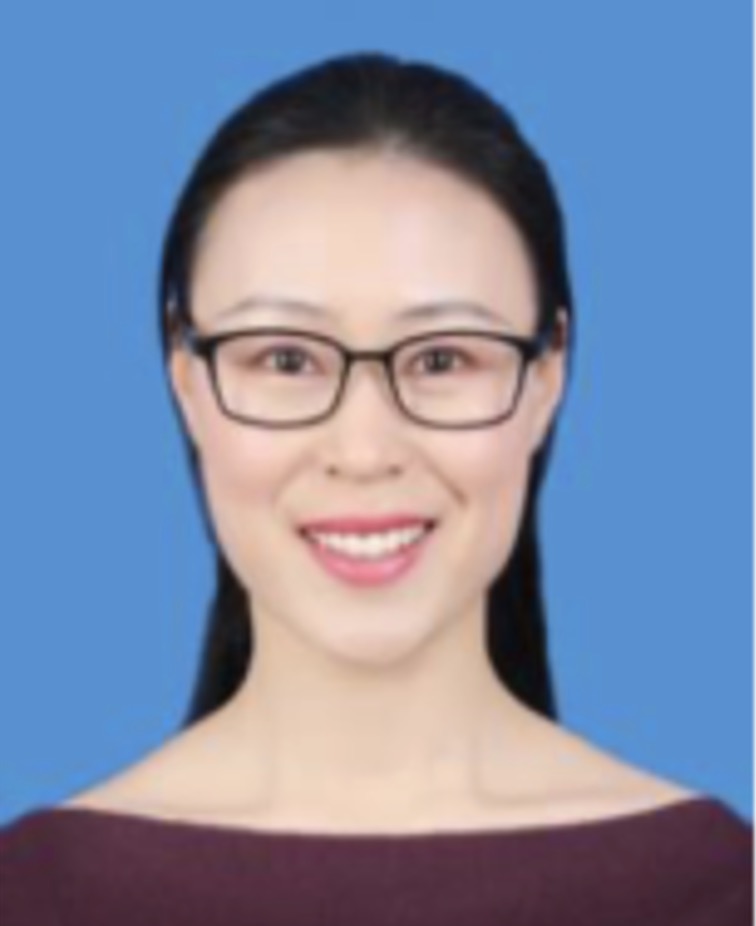}}]{Yingfeng Cai}
    (Senior Member, IEEE) received B.S., M.S., and Ph.D. degrees from the School of Instrument Science and Engineering, Southeast University, Nanjing, China. In 2013, she joined the Automotive Engineering Research Institute at Jiangsu University, where she is currently working as a Professor. She has published more than 100 articles in high level journals including IEEE TRANSACTIONS ON INTELLIGENT TRANSPORTATION SYSTEMS, IEEE TRANSACTIONS ON INTELLIGENT VEHICLES, IEEE TRANSACTIONS ON IMAGE PROCESSING, IEEE TRANSACTIONS ON NEURAL NETWORKS AND LEARNING SYSTEMS, IEEE TRANSACTIONS ON VEHICULAR TECHNOLOGY in the field of sensing and control for intelligent vehicles. Her research interests include computer vision, intelligent transportation systems, and intelligent automobiles. She got the National Fund for Distinguished Young Scholars of China.
\end{IEEEbiography}

\begin{IEEEbiography}[{\includegraphics[width=1.02in,keepaspectratio]{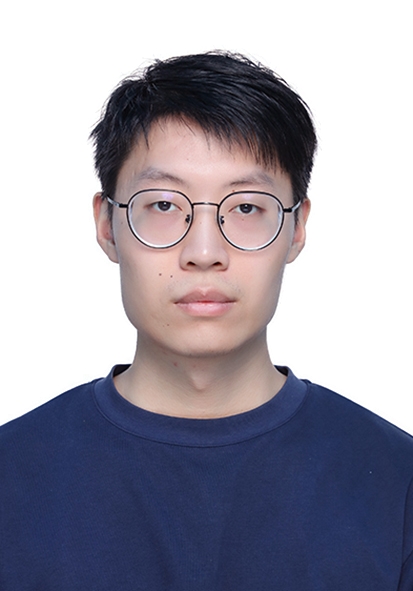}}]{Ziheng Lu}
    received B.S. and M.S. degrees from Jiangsu University, Zhenjiang, China. He is pursuing his Ph.D degree at Jiangsu University. His research interests include SLAM, autonomous driving, and intelligent transportation systems.
\end{IEEEbiography}

\begin{IEEEbiography}[{\includegraphics[width=1.02in,keepaspectratio]{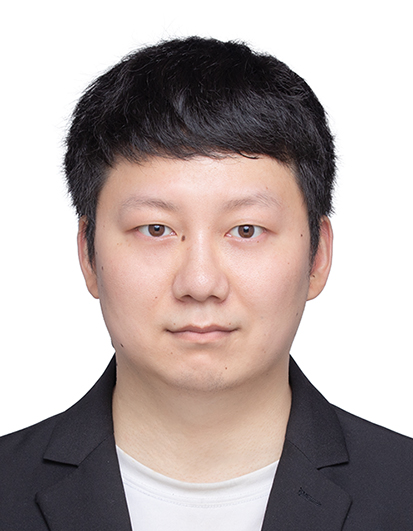}}]{Zhuoyi Jiang}
    received the B.S. degree from Beijing Union University, Beijing, China, and the M.S. degree from Jiangsu University, Zhenjiang, China. He is pursuing his Ph.D degree at Jiangsu University. His research interests include online calibration for vehicle-to-infrastructure systems and holistic driving environment reconstruction.
\end{IEEEbiography}

\begin{IEEEbiography}[{\includegraphics[width=1.02in,keepaspectratio]{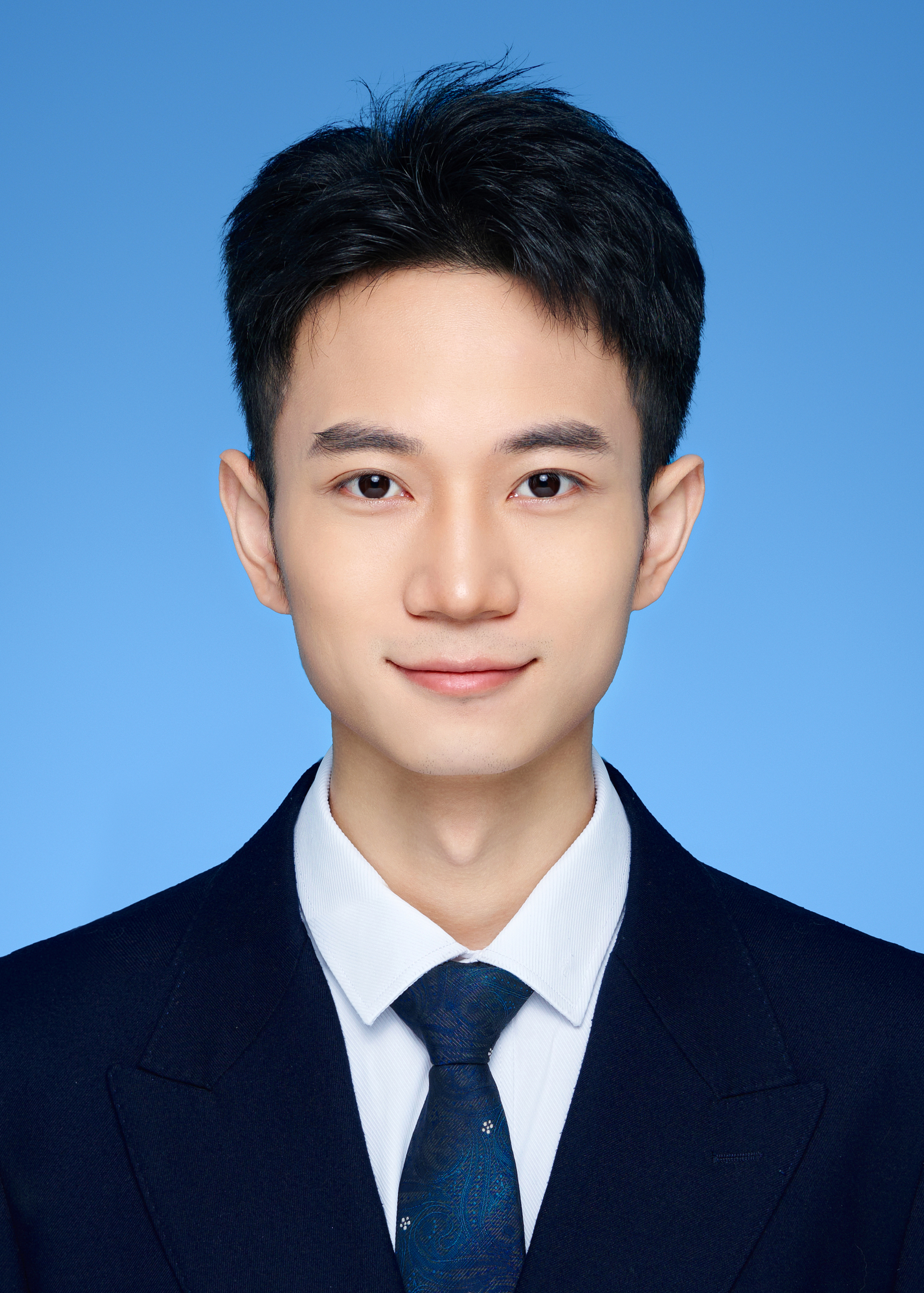}}]{Caizhen He}
    received his B.S. degree from Changzhou University, Changzhou, China. He is pursuing his Ph.D degree at Jiangsu University. His research interests include cooperation perception, deep learning, and environment sensing for intelligent vehicles.
\end{IEEEbiography}

\begin{IEEEbiography}[{\includegraphics[width=1.02in,keepaspectratio]{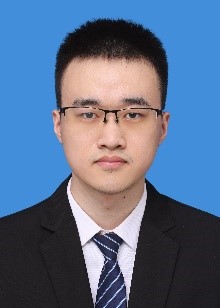}}]{Qilong Wang}
    received his B.S degree from Jiangsu University, Zhenjiang, China. He is pursuing his Ph.D degree at Jiangsu University. His research interests include computer vision, deep learning, and intelligent vehicles.
\end{IEEEbiography}

\begin{IEEEbiography}[{\includegraphics[width=1.02in,keepaspectratio]{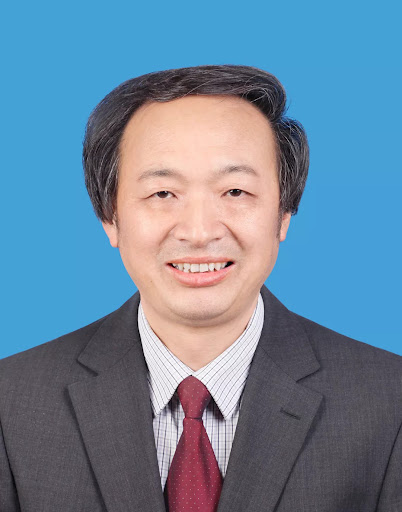}}]{Long Chen}
    received his Ph.D degree in Vehicle Engineering from Jiangsu University, Zhenjiang, China. His research interests include intelligent automobiles and vehicle control systems.
\end{IEEEbiography}

\begin{IEEEbiography}[{\includegraphics[width=1.02in,keepaspectratio]{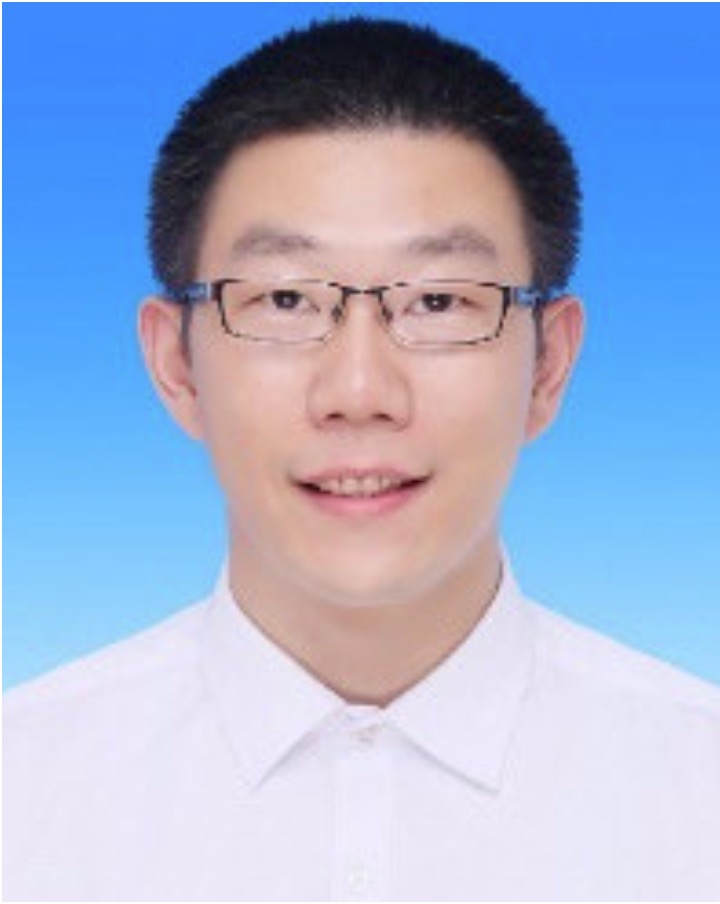}}]{Hai Wang}
    (Senior Member, IEEE) received B.S., M.S., and Ph.D. degrees from the School of Instrument Science and Engineering, Southeast University, Nanjing, China. In 2012, he joined the School of Automotive and Traffic Engineering at Jiangsu University, where he is currently working as a Professor. His research interests include computer vision, intelligent transportation systems, and intelligent vehicles. He has published more than 50 articles in the field of machine vision-based environment sensing for intelligent vehicles. 
\end{IEEEbiography}

\end{document}